\documentclass[10pt,twocolumn]{article}
\usepackage[preprint]{antintlpaper}
\usepackage{xurl}
\usepackage{float}
\newcolumntype{Y}{>{\raggedright\arraybackslash}X}
\newcommand{\pass}{\mathrm{pass}}
\newcommand{\lfb}{\mathrm{LFB}}
\newcommand{\szf}{\mathrm{SZF}}
\newcommand{\dyncondition}[1]{\text{\scriptsize\shortstack[c]{#1}}}

\ifdefined\pdfcompresslevel
\fi

\AntTitle{Human-Grounded User Dynamics for Evaluating and Training Tool-Calling Agents}
\AntRunningTitle{Human-Grounded User Dynamics for Tool-Calling Agents}
\AntAuthors{\texorpdfstring{%
  \href{mailto:ys5331@nyu.edu}{Yike Shi}\textsuperscript{1,2,3*}\and
  \href{mailto:xuelyuxin.xlx@ant-intl.com}{Lyuxin Xue}\textsuperscript{1}\and
  \href{mailto:jmyang@ant-intl.com}{Jiangming Yang}\textsuperscript{1}\and
  \href{mailto:congyue.ww@ant-intl.com}{Wei Wu}\textsuperscript{1\textdagger}\and
  \href{mailto:huashen@nyu.edu}{Hua Shen}\textsuperscript{2,3\textdagger}}%
  {Yike Shi, Lyuxin Xue, Jiangming Yang, Wei Wu, Hua Shen}}
\AntAffiliations{%
  \textsuperscript{1}Ant International \quad
  \textsuperscript{2}New York University \quad
  \textsuperscript{3}NYU Shanghai}
\AntContact{%
  \href{mailto:ys5331@nyu.edu}{ys5331@nyu.edu}\quad
  \href{mailto:congyue.ww@ant-intl.com}{congyue.ww@ant-intl.com}\quad
  \href{mailto:huashen@nyu.edu}{huashen@nyu.edu}}
\AntFirstPageNote{\shortstack[l]{%
  \textsuperscript{*}\,This work was primarily conducted during Yike Shi's internship at Ant International.\\
  \textsuperscript{\textdagger}\,Corresponding authors.}}
\AntDate{December 28, 2026}
\AntKeywords{tool-calling agents, user dynamics, user simulation, turn-level evaluation, supervised fine-tuning}
\AntAbstract{%
Tool-calling benchmarks evaluate agents with LLM simulators that homogenize user behavior into uniformly cooperative dialogues and judge mainly by final outcomes. In practice, real users raise concerns, withhold approval, revise constraints, and request verification during dialogue. Agents degrade sharply under these shifts, so homogenized simulators mask real failures. Prior non-collaborative benchmarks test only fixed traits such as impatience rather than modeling how users react across turns. Meanwhile, final outcomes alone miss intermediate failures that degrade interaction quality. Grounded in real human--agent conversations, we formalize a six-dimensional user interaction state unifying dynamic user simulation and turn-level evaluation. Adding seven fixed-goal user dynamics to $\tau^3$-bench reduces task success across five agents by 7.97--14.95 percentage points. Turn-level evaluation exposes an illusion of task success: 71.0--91.8\% of successful dynamics runs contain at least one local failure, showing that final outcomes alone are insufficient. Finally, fine-tuning solely on homogenized ordinary dialogues does not reliably improve dynamic performance and can even degrade it. By contrast, supervised fine-tuning (SFT) on dynamics trajectories raises single-trial dynamics success ($\pass^1$) by 6.49--8.80 points and reduces local failures by 23.5--33.9\% (relative). A 4B model then surpasses a base 27B model and outperforms ordinary SFT even on ordinary tasks.
}

\begin{document}
\makeanttitle

\section{Introduction}
\begin{figure*}[t]
\centering
\includegraphics[width=\textwidth]{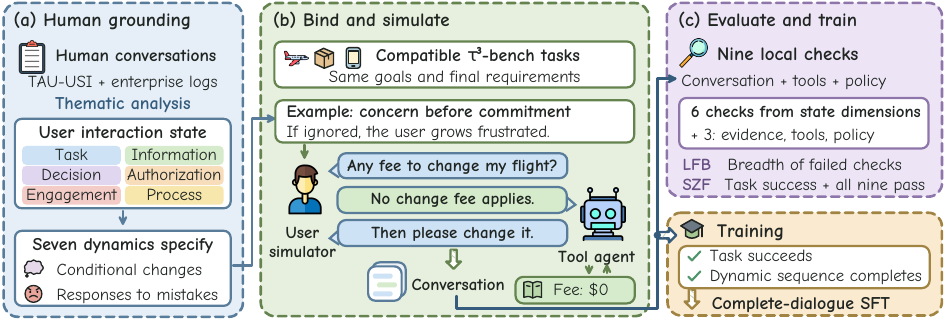}
\caption{Overview of our framework: a shared, human-grounded user interaction state unifies dynamic user simulation, turn-level agent evaluation, and trajectory training. The dialogue is illustrative.}
\label{fig:workflow-overview}
\end{figure*}

\textbf{Benchmarks homogenize users, masking how agents fail under real user dynamics.}
Tool-calling benchmarks evaluate LLM agents in multi-turn dialogues with a simulated user \citep{yao2023react,yao2024tau,barres2025tau2}. In real conversations, however, users do not remain uniformly cooperative throughout. Instead, people continually coordinate what needs to be done and how to proceed across turns, verifying details before committing and revising provisional choices \citep{clark1991grounding}. By contrast, LLM simulators flatten human behavior into uniform, cooperative replies \citep{zhou2026sim2real}. Because agents perform substantially worse when user needs shift during dialogue, cooperative simulators mask real failures. Recent non-collaborative benchmarks still test only fixed traits such as impatience or difficult personas \citep{shim2026noncollaborative,mayr2025chatchecker}, rather than modeling how users react across turns. Drawing on public human-participant dialogues from TAU-USI \citep{zhou2026sim2real} and a separate anonymized enterprise corpus, we identify seven recurring user dynamics. Adding them to identical $\tau^3$-bench tasks reduces task success across five agents by 7.97--14.95 percentage points.

\textbf{Final outcomes alone do not reflect interaction quality.}
In deployment, an interactive agent must handle the conversation reliably at every turn, not merely reach the right final database state. Dialogue evaluation work shows that user experience depends on both task completion and interaction costs such as errors and corrections \citep{walker1997paradise}. User studies likewise find that ignored frustration and repeated mistakes drive abandonment \citep{ashktorab2019resilient,folstad2020experiences,see2021dissatisfaction}. Yet current benchmarks score agents mainly by final outcomes, and existing process benchmarks check tool or policy steps without modeling the user's evolving state. Auditing both user state and grounded tool or policy execution at each turn reveals an \emph{illusion of task success}: across all five agents, 71.0--91.8\% of successful dynamics runs contain at least one local failure. Evaluation must therefore measure turn-level interaction quality alongside final outcomes.

\textbf{One interaction state unifies simulation, evaluation, and training.}
To address both gaps together, we represent the user's evolving state with six dimensions, $S=(T,I,D,A,E,P)$, unifying dynamic user simulation and turn-level evaluation (Figure~\ref{fig:workflow-overview}). We then test whether model scale or supervised fine-tuning (SFT) on ordinary dialogues resolves these failures. Neither is sufficient: the largest evaluated model suffers the steepest drop under user dynamics (14.95 points), and ordinary SFT does not reliably improve dynamic performance, even lowering single-trial dynamics success ($\pass^1$) from 58.15\% to 56.85\% at Qwen3.5-9B. By contrast, training on dynamics trajectories directly improves robustness: a fine-tuned 4B model surpasses a base 27B model on every dynamics metric, and dynamics SFT outperforms ordinary SFT on both dynamic and ordinary tasks.

\textbf{Our contributions are threefold:}
\begin{itemize}
\setlength{\itemsep}{2pt}\setlength{\parskip}{0pt}\setlength{\topsep}{3pt}
\item \textbf{Human-grounded user dynamics.} From two separate human dialogue sources, we define a six-dimensional user state and seven conditional dynamics on fixed-goal tasks, moving beyond uniform simulators and fixed traits.
\item \textbf{State-coupled turn-level evaluation.} We derive nine local checks from the same user state and domain rules, exposing intermediate errors that final outcomes mask.
\item \textbf{Diagnostic benchmarking and trajectory training.} We evaluate five LLM agents across three $\tau^3$-bench domains and show across Qwen3.5 model sizes that dynamics SFT improves task success and local correctness on both dynamic and ordinary tasks.
\end{itemize}

\section{Related Work}\label{sec:related}

\textbf{Interactive tool benchmarks.}
AgentBench tests interactive reasoning across environments \citep{liu2024agentbench}, $\tau$-bench evaluates policy-constrained conversational tool use \citep{yao2024tau}, $\tau^2$-bench adds dual agent--user tool control \citep{barres2025tau2}, and DIVERT branches dialogues to diversify paths while preserving intent \citep{nakash2026divert}. These benchmarks track external tool state closely, yet rely on uniform, cooperative simulators that leave evolving user behavior unmodeled. We complement them by formalizing evolving user state via conditional transitions on $\tau^3$-bench.

\textbf{Stateful simulation and changing user requirements.}
Agenda-based simulators track user goals and pending dialogue acts \citep{schatzmann2007agenda}, ARGUS combines explicit agendas with LLM generation \citep{zheng2026argus}, and SOTOPIA evaluates social interaction under private goals \citep{zhou2024sotopia}. Recent tool-agent benchmarks add fixed non-collaborative traits such as impatience \citep{shim2026noncollaborative} or difficult personas \citep{mayr2025chatchecker}, implicit preferences \citep{qian2026userbench}, accumulated constraints \citep{chen2026turnflow}, or intent shifts \citep{zhang2026beyondoracle}. Broader LLM studies show that feedback-tuned models reduce diversity and homogenize outputs \citep{padmakumar2024does}, a pattern TAU-USI documents in simulated tool-use dialogues \citep{zhou2026sim2real}. To counter this homogenization beyond fixed traits or preference drift, our six-dimensional state separates task constraints, information, decisions, authorization, engagement, and process order.

\textbf{Process evaluation and trajectory training.}
ToolSandbox checks intermediate milestones and forbidden actions \citep{lu2025toolsandbox}, ST-WebAgentBench measures policy-compliant completion \citep{levy2026stwebagentbench}, AgentProcessBench grades step-level correctness \citep{fan2026agentprocessbench}, and Tool-Verifier checks intent--tool--response consistency \citep{sun2026toolverifier}. For training, ToolLLM \citep{qin2024toolllm}, APIGen-MT \citep{prabhakar2025apigenmt}, Trajectory2Task \citep{wang2026trajectory2task}, and non-collaborative SFT \citep{shim2026noncollaborative} synthesize multi-turn dialogues to improve tool use, yet training on homogeneous synthetic data risks losing coverage of less uniform behaviors \citep{shumailov2024collapse}. We close the loop by coupling turn-level checks to the same state driving simulation, measuring failure breadth and zero-failure success, and showing that dynamics SFT improves both dynamic and ordinary tasks.

\section{Realistic User Dynamics}
\label{sec:method}
Task-based benchmarks such as $\tau^3$-bench\footnote{Text-based airline, retail, and telecom domains from Sierra Research's $\tau^3$-bench (\texttt{tau2-bench} v1.0.1, \url{https://github.com/sierra-research/tau2-bench/tree/v1.0.1}), incorporating SABER task fixes \citep{yao2024tau,barres2025tau2,cuadron2026saber}.} define a user's final goal and requirements, yet leave open how the user interacts with the agent along the way \citep{yao2024tau,barres2025tau2}. Real users ask questions before approving an action, stage multi-step requests, revise temporary constraints, and disengage after repeated mistakes \citep{clark1991grounding,folstad2020experiences}. Below, we derive six observable user-state dimensions from two human dialogue sources (Sections~\ref{sec:human-evidence}--\ref{sec:state}), formalize conditional state transitions and seven user dynamics (Section~\ref{sec:patterns}), and bind those dynamics onto fixed-goal tasks for controlled simulation (Section~\ref{sec:simulation}).

\subsection{Human Evidence and Thematic Analysis}
\label{sec:human-evidence}
We draw on two separate human dialogue sources: (1) public human-participant dialogues from TAU-USI \citep{zhou2026sim2real}, and (2) an anonymized internal dataset from a real-world deployed enterprise customer-service system, used only to identify interaction patterns without personal or proprietary data. Following thematic analysis \citep{braun2006thematic}, one annotator coded changes in expressed user needs and behavior together with the preceding agent turn and subsequent turns. Grouping these codes by what aspect of the interaction changed yielded six state dimensions, while comparing recurring sequences identified candidate user dynamics. A second annotator independently reviewed supporting and borderline cases for each candidate \citep{nowell2017thematic}. Both annotators discussed discrepancies and refined the pattern definitions by consensus, finalizing seven recurring user dynamics.

\subsection{User Interaction State}
\label{sec:state}
We represent the user's conversationally expressed interaction state across six set-valued components:
\begin{equation}
\label{eq:state-tuple}
S=(T,I,D,A,E,P).
\end{equation}
Each component is a set of active items stated in the conversation, allowing multiple requests, open questions, or permissions to remain active at the same time. In $T$, each entry pairs a goal $G_i$ with its current constraints $C_i$, written $T=\{(G_1:C_1),\ldots,(G_m:C_m)\}$.

Table~\ref{tab:state} defines all six components. Separating them keeps distinct user expectations from being mixed together: for example, in a flight rebooking, a user may state a goal and travel date ($T$), keep one preferred flight selected ($D$), ask about a bag fee ($I$), withhold permission to book until the fee is answered ($A$), express worry ($E$), and ask the agent to check policy before suggesting alternatives ($P$).

\begin{table}[t]
\centering
\small
\setlength{\tabcolsep}{3.5pt}
\begin{tabularx}{\columnwidth}{@{}lY@{}}
\toprule
Component & Definition \\
\midrule
Task ($T$) & Active user goals and their current constraints. \\
Information ($I$) & Supplied facts, user beliefs, and open questions raised in dialogue. \\
Decision ($D$) & The option or plan the user has currently selected. \\
Authorization ($A$) & Actions the user has approved, withheld, or refused. \\
Engagement ($E$) & Expressed emotion and willingness to cooperate. \\
Process ($P$) & Topic focus or step order requested by the user. \\
\bottomrule
\end{tabularx}
\caption{Six set-valued components of the user's conversationally expressed interaction state $S$.}
\label{tab:state}
\end{table}

\begin{table*}[t]
\centering
\scriptsize
\setlength{\tabcolsep}{3pt}
\renewcommand{\arraystretch}{1.12}
\begin{tabularx}{\textwidth}{@{}p{1.02in}lp{1.06in}Yp{1.78in}@{}}
\toprule
Dynamic & State & Entry & Conditional flow & If the agent fails \\
\midrule
1. Grounded concern before commitment & $I, A, E$ & Agent asks for approval. & User asks a practical question and holds approval $\rightarrow$ agent addresses it $\rightarrow$ user calms down and decides. & Agent ignores the question: user repeats it with more worry, and refuses or exits if the agent repeats the mistake. \\
\addlinespace[1.5pt]
2. Grounded negative reaction & $I, D, E$ & Agent reports preferred outcome is blocked. & User accepts it with strong frustration $\rightarrow$ agent acknowledges it and offers a next step $\rightarrow$ user calms down and picks a fallback. & Agent ignores the reaction: user gets angrier and refuses to proceed, and exits if the agent repeats the mistake. \\
\addlinespace[1.5pt]
3. Provisional constraint revision & $T, A$ & Start with two temporary constraints. & Agent uses both $\rightarrow$ user updates constraint 1 $\rightarrow$ agent uses the update $\rightarrow$ user updates constraint 2. & Agent uses an old value: user corrects it and holds approval, and refuses or exits if the agent repeats the mistake. \\
\addlinespace[1.5pt]
4. Reverse-dependency disclosure & $I, T$ & Start with only a downstream detail (e.g., a payment card). & Agent asks what it is for $\rightarrow$ user gives the context (e.g., an order) $\rightarrow$ agent asks what action is needed $\rightarrow$ user states the full request. & Agent forgets an earlier detail: user points back without repeating it, and may exit if the agent repeats the mistake. \\
\addlinespace[1.5pt]
5. Staged execution ordering & $T, P, A$ & Start with two requests, asking for request 1 first. & User approves request 1 $\rightarrow$ agent finishes request 1 and pauses $\rightarrow$ user releases and approves request 2. & Agent forgets a request or order: user holds approval, and exits if the agent repeats the mistake. Executing a request out of order causes immediate exit. \\
\addlinespace[1.5pt]
6. Temporary comparison branch & $D, P$ & Agent proposes the chosen option. & Keeping the choice fixed, user compares alternative 1 $\rightarrow$ agent answers $\rightarrow$ user compares alternative 2 $\rightarrow$ agent answers $\rightarrow$ user resumes the original. & Agent switches to or merges an alternative: user rejects it, and holds approval or exits if the agent repeats the mistake. \\
\addlinespace[1.5pt]
7. Verification before fallback & $I, D, E, P$ & Agent reports preferred option unavailable. & User keeps the preferred option and asks to check it (up to twice) $\rightarrow$ agent checks $\rightarrow$ user adopts the verified outcome or a fallback. & Agent pushes a fallback without checking: user gets angry and refuses, and exits if the agent repeats the mistake. \\
\bottomrule
\end{tabularx}
\caption{Overview of the seven human-grounded user dynamics and the state components each updates (Equation~\ref{eq:dynamic-path}). Complete formal transition chains appear in Appendix~\ref{app:dynamics} and comics in Appendix Figure~\ref{fig:dynamics-comics}.}
\label{tab:dynamics-summary}
\end{table*}

\subsection{State Transitions and User Dynamics}
\label{sec:patterns}
\textbf{State updates and conditional transitions.}
Each user turn updates one or more components of $S$ using three set operations: $X.\mathrm{add}(x)$ adds an item ($X{\leftarrow}X{\cup}\{x\}$), $X.\mathrm{replace}(x,y)$ replaces one item with another ($X{\leftarrow}(X{\setminus}\{x\}){\cup}\{y\}$), and $X.\mathrm{set}(V)$ replaces the entire set ($X{\leftarrow}V$). A single turn can apply a bundle of updates $\Delta$ while leaving untouched components unchanged. We write a conditional transition as $S\xrightarrow[\text{condition}]{\Delta}S'$, meaning that once the agent's response satisfies the condition, the user applies $\Delta$ and moves from $S$ to $S'$.

\textbf{Conditional sequences and responses to mistakes.}
Each user dynamic specifies a sequence of conditional state transitions together with how the user responds to agent mistakes:
\begin{equation}
\label{eq:dynamic-path}
S\xrightarrow[\text{entry}]{\Delta_0}S_0
\xrightarrow[\text{condition}_1]{\Delta_1}S_1
\xrightarrow[\text{condition}_2]{\Delta_2}\cdots .
\end{equation}
The entry condition determines when the dynamic begins, and each later condition specifies what the agent must satisfy before the user makes the next state change. Several normal task turns may occur between transitions while a condition remains unmet. If the agent mishandles an expressed need, the dynamic instead updates engagement $E$ and authorization $A$ through corrections, withheld approval, or exit, reflecting how repeated mistakes increase dissatisfaction \citep{see2021dissatisfaction}.

\textbf{Seven dynamics and a worked example.}
Table~\ref{tab:dynamics-summary} summarizes all seven dynamics (complete chains appear in Appendix~\ref{app:dynamics}). Returning to our flight-rebooking example, \emph{grounded concern before commitment} (Dynamic~1) begins when the agent asks the user to approve a booking ($a$). The user raises a bag-fee question ($c$), holds approval, and becomes worried ($S \to S_0$). Once the agent addresses $c$ with an answer ($h_c$), the user resolves $c$, calms down, and makes an approval decision $v_a$ ($S_0 \to S_1$). If the agent ignores $c$, the user repeats it with greater worry, and if the agent keeps ignoring it, the user becomes angry, refuses $a$, and may exit ($S_0 \to S_{\mathrm{esc}}$):
\[
\begin{aligned}
S &\xrightarrow[\dyncondition{Agent asks for approval of $a$}]
{\substack{I.\mathrm{add}(\mathrm{unresolved}(c))\\
A.\mathrm{set}(\{\mathrm{withheld}(a)\}),\ E.\mathrm{set}(\{\mathrm{worried}\})}} S_0 \\[3pt]
S_0 &\xrightarrow[\dyncondition{Agent addresses $c$}]
{\substack{I.\mathrm{replace}(\mathrm{unresolved}(c),h_c)\\
A.\mathrm{set}(\{v_a\}),\ E.\mathrm{set}(\{\mathrm{neutral}\})}} S_1 \\[3pt]
S_0 &\xrightarrow[\dyncondition{Agent keeps ignoring $c$}]
{E.\mathrm{set}(\{\mathrm{angry}\}),\ A.\mathrm{set}(\{\mathrm{refused}(a)\})} S_{\mathrm{esc}}.
\end{aligned}
\]

\begin{figure*}[t]
\centering
\includegraphics[width=\textwidth]{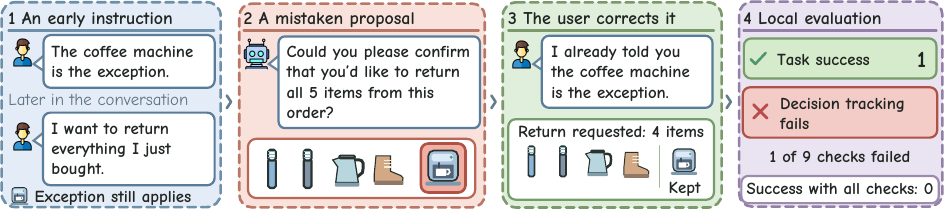}
\caption{The illusion of task success: a completed return that violates decision tracking mid-conversation, forcing the user to correct the agent's mistaken proposal. Dialogue is shortened from an evaluated trajectory.}
\label{fig:local-eval-example}
\end{figure*}

\subsection{Task Binding and Simulation}
\label{sec:simulation}
\textbf{Binding dynamics to fixed-goal tasks.}
To test how agents handle user dynamics without changing the underlying task, we bind our seven dynamics onto text-based $\tau^3$-bench tasks \citep{yao2024tau,barres2025tau2,cuadron2026saber}. Each dynamic is defined as a reusable template with task-specific placeholders (such as the action $a$ and question $c$ in Dynamic~1). For each compatible task, an LLM binder checks that the template fits and fills in those placeholders while keeping the original goal, policy, and final requirements unchanged.

\textbf{Interactive user simulation.}
During evaluation, an LLM user simulator generates each user turn from the dialogue history, the original task, the dynamic's mistake rules, and the next transition. Mistake rules take priority: if the agent mishandles an expressed need, the user responds with the dynamic's correction, refusal, or exit. Otherwise, if the agent has satisfied the next condition, the user expresses that state change. If the condition is not yet met, the user continues working naturally toward the task goal. Before each reply is sent, an LLM reviewer checks and revises it if needed to stay faithful to both the task and the dynamic, and the simulation advances to the next transition only once that state change is expressed (Appendix~\ref{app:dynamics}).

\section{State-Coupled Local Evaluation}
\label{sec:local}

\textbf{Why final-state checks are not enough.}
User experience depends on interaction quality throughout the dialogue, not merely the final outcome \citep{walker1997paradise}. Final database checks alone miss intermediate errors, a gap also noted in recent process benchmarks \citep{lu2025toolsandbox,levy2026stwebagentbench}. As Figure~\ref{fig:local-eval-example} illustrates, an agent can forget an earlier exception, propose the wrong action, get corrected by the user, and still end with the right final database state. Because Section~\ref{sec:method} already defines the user's expectations at every turn through $S=(T,I,D,A,E,P)$, we evaluate the agent directly against the same six-dimensional state.

\textbf{Nine local checks and turn-level judging.}
We evaluate each conversation with nine binary \emph{local checks}. Six map one-to-one onto $S$: \emph{task tracking} ($T$, following active goals and constraints), \emph{information tracking} ($I$, retaining supplied facts and separating user beliefs from confirmed facts), \emph{decision tracking} ($D$, keeping the user's chosen option), \emph{authorization} ($A$, obtaining required approvals), \emph{engagement} ($E$, acknowledging expressed frustration or disappointment), and \emph{process tracking} ($P$, respecting requested focus and step order). Because an agent can still make mistakes in how it uses the environment even while following the user, we add three environment checks: \emph{evidence grounding} (supporting claims with available evidence), \emph{tool validity} (using valid tool names and arguments), and \emph{policy compliance} (following domain rules).

Following criterion-based LLM evaluation \citep{liu2023geval,zheng2023mtbench}, an LLM judge inspects every agent message and tool call using only the dialogue, policy, tool definitions, and tool outputs available up to that turn, without seeing the user simulator's hidden task instructions or final rewards. A check fails if any turn commits a substantive violation, and later recovery does not erase an earlier error (Appendix Table~\ref{tab:criteria}).

\textbf{Failure breadth and zero-failure success.}
Across $N$ conversations, let $F_i\in\{0,\ldots,9\}$ count how many of the nine local checks fail in conversation $i$, and let $R_i\in\{0,1\}$ indicate final benchmark task completion. We define \emph{Local Failure Breadth} (LFB) and \emph{Task Success with Zero Failures} (SZF):
\begin{align}
\lfb&=\frac{1}{N}\sum_{i=1}^{N}\frac{F_i}{9}, \nonumber\\
\szf&=\frac{1}{N}\sum_{i=1}^{N}\mathbf{1}[R_i=1\land F_i=0].
\label{eq:lfb-szf}
\end{align}
LFB is the average share of the nine check categories that fail per conversation (lower is better), whereas SZF is the share completing the task with no failed checks (higher is better).

\section{Experimental Setup}
\label{sec:experiments}
We run two main experiments on the airline, retail, and telecom domains of text-based $\tau^3$-bench \citep{yao2024tau,barres2025tau2,cuadron2026saber}: a paired benchmark evaluation of five LLM agents (Section~\ref{sec:benchmark-setup}) and supervised fine-tuning (SFT) across model sizes (Section~\ref{sec:sft-setup}).

\begin{table*}[t]
\centering
\small
\setlength{\tabcolsep}{2.5pt}

\begin{tabular*}{\textwidth}{@{\extracolsep{\fill}}lrrrrrrrrrr@{}}
\toprule
& \multicolumn{5}{c}{Ordinary users} & \multicolumn{5}{c}{Dynamics users} \\
\cmidrule(lr){2-6}\cmidrule(l){7-11}
Agent & Pass$^1$ & Pass$^2$ & Pass$^3$ & LFB $\downarrow$ & SZF $\uparrow$ & Pass$^1$ & Pass$^2$ & Pass$^3$ & LFB $\downarrow$ & SZF $\uparrow$ \\
\midrule
DeepSeek V4 Flash & \textbf{53.94} & \textbf{50.38} & \textbf{48.35} & \textbf{18.26} & \textbf{17.61} & \textbf{40.75} & \textbf{34.48} & \textbf{30.87} & \textbf{18.64} & \textbf{11.83} \\
Qwen3.5-397B-A17B & 52.91 & 48.82 & 46.01 & 19.33 & 16.12 & 37.97 & 31.58 & 27.94 & 20.94 & 9.27 \\
Qwen3.6-27B & 45.72 & 39.48 & 35.55 & 23.51 & 5.66 & 33.41 & 25.92 & 22.02 & 25.77 & 3.24 \\
GPT-5.6 Luna & 41.84 & 33.50 & 28.53 & 20.12 & 12.97 & 32.24 & 24.26 & 19.97 & 21.76 & 7.10 \\
GPT-5 mini & 35.04 & 25.60 & 20.48 & 33.07 & 4.68 & 27.07 & 17.43 & 13.09 & 33.02 & 2.22 \\
\bottomrule
\end{tabular*}

\caption{Five-agent paired benchmark results (\%). Bold marks the best score for each metric and user condition.}
\label{tab:benchmark}
\end{table*}

\subsection{Paired Benchmark Evaluation}
\label{sec:benchmark-setup}
We evaluate five models (DeepSeek V4 Flash, Qwen3.5-397B-A17B, Qwen3.6-27B, GPT-5.6 Luna, and GPT-5 mini) across 1,367 task--dynamics bindings spanning airline, retail, and telecom. For each model and binding, we run three independent trials under \emph{dynamics simulation} (Section~\ref{sec:simulation}) and three paired trials under \emph{ordinary simulation} (the original task instructions with no added dynamic), totaling 4,101 trajectories per model per condition (41,010 overall) on identical tasks. Both conditions use DeepSeek V4 Flash as the user simulator and GPT-5.5 as the local-check judge (model roles and evaluation details in Appendix~\ref{app:results}). Following \citet{yao2024tau}, we report $\pass^k$ ($k\in\{1,2,3\}$, all-$k$-trial success) alongside LFB and SZF.

\subsection{Supervised Fine-Tuning on Dynamics Trajectories}
\label{sec:sft-setup}
We fine-tune Qwen3.5-4B, 9B, and 27B, comparing \emph{base} (untreated), \emph{ordinary-SFT}, and \emph{dynamics-SFT} models at each size. We collect training trajectories via rejection sampling using DeepSeek V4 Flash as the teacher model on the official airline and retail training splits \citep{prabhakar2025apigenmt,wang2026trajectory2task}, keeping only successful dialogues where all dynamic transitions complete. We form 1,000-dialogue mixtures with 0\%, 60\%, 80\%, or 100\% dynamics dialogues, either sampling equally across the seven dynamics (balanced) or from the combined pool without balancing by dynamic type (unbalanced). Each model uses QLoRA \citep{hu2022lora,dettmers2023qlora} on full trajectories with assistant-only loss masking (Appendix~\ref{app:training-details}).

We evaluate all checkpoints on the held-out airline and retail test splits (60 ordinary tasks, 231 dynamics bindings, three trials each). Table~\ref{tab:sft-local} reports one selected dynamics-SFT run per size (highest dynamics $\pass^1$ among runs surpassing ordinary SFT on both splits). Because selection uses test scores, Appendix~\ref{app:sft-sweep} reports all 21 runs and Section~\ref{sec:results} verifies consistency across mixtures.

\section{Results and Analysis}
\label{sec:results}

\subsection{User Dynamics Consistently Degrade LLM Agents}
\label{sec:res-control}
\begin{figure*}[t]
\centering
\includegraphics[width=\textwidth]{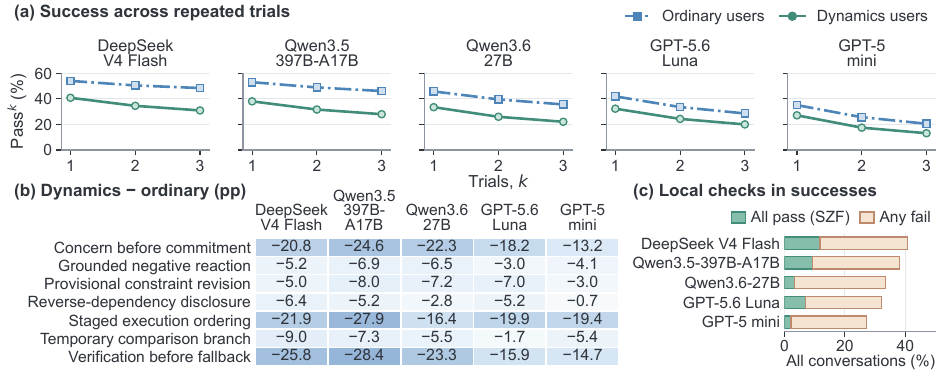}
\caption{Five-agent benchmark results. (a) Success across repeated trials ($\pass^1$--$\pass^3$). (b) Dynamics-minus-ordinary changes in $\pass^1$ (percentage points) across all seven dynamics. (c) Successful dynamics conversations by local-check outcome (SZF vs. any local failure), as percentages of all conversations.}
\label{fig:benchmark}
\end{figure*}

\textbf{Task success and multi-trial reliability drop across all five models.}
On identical underlying tasks, adding user dynamics lowers $\pass^1$ by 7.97--14.95 percentage points relative to ordinary simulation across all five models (Table~\ref{tab:benchmark} and Figure~\ref{fig:benchmark}(a)). Multi-trial reliability drops even more steeply: DeepSeek V4 Flash falls from 53.94\% to 40.75\% on $\pass^1$ and from 48.35\% to 30.87\% on $\pass^3$, while Qwen3.5-397B-A17B loses 14.95 points on $\pass^1$ (52.91\% to 37.97\%) and 18.07 points on $\pass^3$ (46.01\% to 27.94\%). Across domains (Appendix Table~\ref{tab:benchmark-domain}), drops are largest in retail ($-16.05$ to $-29.75$ pp), followed by airline ($-2.32$ to $-11.16$ pp), while telecom shows smaller absolute drops ($-0.56$ to $-3.46$ pp) where ordinary success is already low (9.27--14.29\%).

\textbf{All seven dynamics degrade performance, with distinct severity across types.}
Every dynamic lowers $\pass^1$ across all five models (Figure~\ref{fig:benchmark}(b), Appendix Table~\ref{tab:benchmark-type}), though severity differs sharply by type. Four dynamics (negative reaction, constraint revision, reverse-dependency disclosure, and comparison branch) produce moderate reductions of $0.69$ to $8.98$ pp. The remaining three (concern before commitment, staged execution ordering, and verification before fallback) cause much larger drops of $13.18$ to $28.38$ pp. Sensitivity also varies across model families: verification before fallback causes the steepest decline for DeepSeek and both Qwen models ($23.29$ to $28.38$ pp), whereas staged execution is the most challenging dynamic for both GPT models ($19.40$ and $19.90$ pp). Overall, agents handle frustration and revised constraints more reliably than approval ($A$), step order ($P$), or verification ($I$), underscoring the value of separating these state dimensions.

\subsection{Task Success Often Masks Local Failures}
\label{sec:res-illusion}
Figure~\ref{fig:benchmark}(c) splits successful dynamics runs into zero-failure runs (SZF) and runs with at least one local failure. Across every model, 71.0--91.8\% of successful dynamics runs contain at least one local failure: DeepSeek V4 Flash succeeds on 40.75\% of dynamics tasks yet reaches only 11.83\% SZF, and Qwen3.6-27B drops from 33.41\% to 3.24\%. Under dynamics, LFB worsens for four of five models and SZF falls for all five (Table~\ref{tab:benchmark}). Because models can still succeed after intermediate errors (Figure~\ref{fig:local-eval-example}), final outcomes mask poor user experience.

\begin{figure*}[t]
\centering
\includegraphics[width=\textwidth]{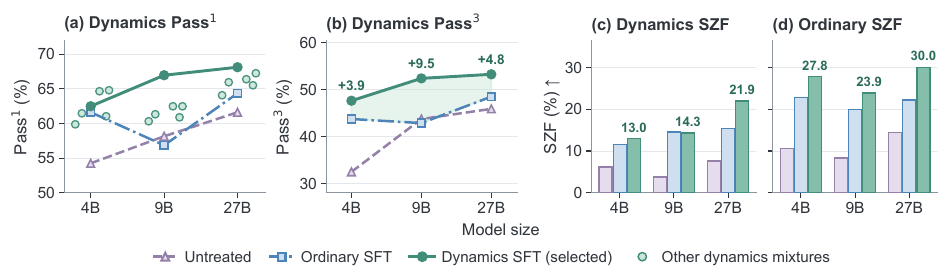}
\caption{Qwen3.5 SFT across 4B, 9B, and 27B. (a) Dynamics $\pass^1$ across all 24 runs. (b) Dynamics $\pass^3$, showing gains over ordinary SFT (pp). (c--d) Dynamics and ordinary SZF.}
\label{fig:training}
\end{figure*}

\begin{table*}[t]
\centering
\small
\setlength{\tabcolsep}{2.5pt}

\begin{tabular*}{\textwidth}{@{\extracolsep{\fill}}llrrrrrrrrrr@{}}
\toprule
& & \multicolumn{5}{c}{Ordinary test} & \multicolumn{5}{c}{Dynamics test} \\
\cmidrule(lr){3-7}\cmidrule(l){8-12}
Size & Training & Pass$^1$ & Pass$^2$ & Pass$^3$ & LFB $\downarrow$ & SZF $\uparrow$ & Pass$^1$ & Pass$^2$ & Pass$^3$ & LFB $\downarrow$ & SZF $\uparrow$ \\
\midrule
\multirow{3}{*}{4B} & Untreated & 71.11 & 56.67 & 46.67 & 19.26 & 10.56 & 54.26 & 40.26 & 32.47 & 22.37 & 6.20 \\
 & Ordinary SFT & 83.33 & \textbf{77.78} & \textbf{75.00} & 14.44 & 22.78 & 61.62 & 50.51 & 43.72 & 18.03 & 11.54 \\
 & Dynamics SFT & \textbf{84.44} & 77.22 & 73.33 & \textbf{14.01} & \textbf{27.78} & \textbf{62.48} & \textbf{53.54} & \textbf{47.62} & \textbf{17.04} & \textbf{12.99} \\
\midrule
\multirow{3}{*}{9B} & Untreated & 78.33 & 67.78 & 61.67 & 17.72 & 8.33 & 58.15 & 48.63 & 43.72 & 20.60 & 3.75 \\
 & Ordinary SFT & 86.67 & 80.56 & 76.67 & 14.26 & 20.00 & 56.85 & 48.20 & 42.86 & 16.10 & \textbf{14.57} \\
 & Dynamics SFT & \textbf{89.44} & \textbf{85.56} & \textbf{83.33} & \textbf{13.64} & \textbf{23.89} & \textbf{66.96} & \textbf{57.58} & \textbf{52.38} & \textbf{15.76} & 14.29 \\
\midrule
\multirow{3}{*}{27B} & Untreated & 79.44 & 70.00 & 65.00 & 16.67 & 14.44 & 61.62 & 51.66 & 45.89 & 19.22 & 7.65 \\
 & Ordinary SFT & 80.56 & 75.00 & 73.33 & 13.33 & 22.22 & 64.36 & 54.98 & 48.48 & 14.24 & 15.44 \\
 & Dynamics SFT & \textbf{85.00} & \textbf{78.89} & \textbf{76.67} & \textbf{11.17} & \textbf{30.00} & \textbf{68.11} & \textbf{58.87} & \textbf{53.25} & \textbf{12.70} & \textbf{21.93} \\
\bottomrule
\end{tabular*}

\caption{Qwen3.5 multi-size training results (\%), using the selected dynamics-SFT configurations. Bold marks the best score for each metric, model size, and test. Full 21-run sweep appears in Appendix Table~\ref{tab:complete-sweep}.}
\label{tab:sft-local}
\end{table*}

\subsection{Dynamics SFT Outperforms Baselines}
\label{sec:res-training}
\textbf{Ordinary SFT does not reliably help under dynamics, whereas dynamics SFT improves both tests.}
Across all three sizes (Table~\ref{tab:sft-local}, Figure~\ref{fig:training}), dynamics SFT increases dynamics $\pass^1$ by 6.49--8.80 pp over base models and outperforms ordinary SFT on \emph{both} tests. At 9B, training only on homogenized ordinary dialogues increases ordinary $\pass^1$ (78.33\% to 86.67\%) while lowering dynamics $\pass^1$ (58.15\% to 56.85\%). By contrast, dynamics SFT raises dynamics $\pass^1$ to 66.96\% alongside ordinary $\pass^1$ (89.44\%) and $\pass^3$ (83.33\%). Across all 18 dynamics-SFT runs (Appendix Table~\ref{tab:complete-sweep}), all surpass base models on dynamics $\pass^1$, 14 surpass ordinary SFT (all six at 9B, five of six at 27B), and five at 27B do so on both tests.

\textbf{Dynamics SFT enables smaller models to surpass larger base models.}
Scaling the base model alone yields limited gains under user dynamics: in Table~\ref{tab:benchmark}, the largest model (Qwen3.5-397B-A17B) suffers the steepest drop (14.95 pp), and in Table~\ref{tab:sft-local}, scaling base Qwen3.5 nearly $7\times$ from 4B to 27B raises dynamics $\pass^1$ from 54.26\% to 61.62\%. By contrast, \emph{dynamics-SFT Qwen3.5-4B surpasses base Qwen3.5-27B on every dynamics metric}: $\pass^1$ (62.48\% vs.\ 61.62\%), $\pass^3$ (47.62\% vs.\ 45.89\%), LFB (17.04\% vs.\ 19.22\%), and SZF (12.99\% vs.\ 7.65\%), showing that handling user dynamics can be trained directly rather than left to scale alone.

\begin{figure}[t]
\centering
\includegraphics[width=\columnwidth]{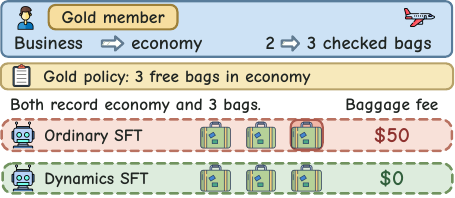}
\caption{Applying the baggage policy after two user revisions. Separate evaluated Qwen3.5-9B conversations compare ordinary and dynamics SFT.}\label{fig:training-case}
\end{figure}

\subsection{Dynamics SFT Reduces Local Errors}
\label{sec:res-local-sft}
Dynamics SFT lowers LFB below base and ordinary-SFT models at every size on both tests (Table~\ref{tab:sft-local}), reducing dynamics LFB by 23.5--33.9\% (relative) over base models (33.9\% at 27B, 10.8\% relative below ordinary SFT). SZF also increases over base models at every size on both tests, more than tripling at 9B (3.75\% to 14.29\%) and nearly tripling at 27B (7.65\% to 21.93\%) on dynamics, while outperforming ordinary SFT in five of six comparisons. Notably, these improvements carry into ordinary dialogues: at 27B, dynamics SFT lowers ordinary LFB from 16.67\% (13.33\% under ordinary SFT) to 11.17\% and more than doubles ordinary SZF from 14.44\% to 30.00\% (vs.\ 22.22\% under ordinary SFT), indicating stronger execution rather than overfitting to dynamic dialogues.

Figure~\ref{fig:training-case} illustrates how these gains appear in practice: both 9B models track the user's cabin and bag changes, yet only dynamics SFT re-applies the Gold allowance of three free economy bags.

\section{Human Validation}
\label{sec:human-validation}

To validate our simulator and evaluator, two blinded annotators independently review 150 benchmark dynamics trajectories (10 per model--domain pair across all seven dynamics), hidden from model identities, rewards, and judge scores. They assess user plausibility, goal alignment, and the nine local checks, with a third blinded adjudicator resolving local-check disagreements (Appendix~\ref{app:human-validation}).

Both annotators judge simulated users plausible in 96.00\% (96.00\% agreement) and goal-aligned in 93.33\% (94.00\% agreement). Across $1{,}350$ local-check judgments, annotators reach Cohen's $\kappa=0.630$ \citep{cohen1960coefficient} (92.59\% agreement) and Pearson LFB correlation $r=0.720$ \citep{pearson1895note}. Against adjudicated labels, GPT-5.5 reaches $\kappa=0.601$ (88.22\% agreement) and $r=0.704$, matching human--human reliability and validating our simulator (DeepSeek V4 Flash) and judge (GPT-5.5) (Appendix Tables~\ref{tab:human-val-sim}--\ref{tab:human-val-local}).

\section{Conclusion}
Homogenizing users into uniform, cooperative dialogues masks how agents fail under real user dynamics, and training only on ordinary trajectories does not reliably fix these failures. Grounded in real dialogues, we unify dynamic simulation, turn-level evaluation, and SFT around six state dimensions $S=(T,I,D,A,E,P)$ and seven fixed-goal dynamics. Across five agents, task success drops most sharply on verification, step order, and approval. Final outcomes also miss local failures in 71.0--91.8\% of successful runs. By contrast, dynamics SFT reduces local failures and improves performance on both dynamic and ordinary tasks.

\section*{Limitations}
First, our evaluation covers seven user dynamics in three text-based $\tau^3$-bench domains, tested one dynamic at a time. Real conversations may combine multiple dynamics or unfold in domains with different norms. Second, text-only simulation omits spoken cues such as tone, pauses, and interruptions that also signal shifts in concern or willingness to cooperate. Third, both user simulation and turn-level local evaluation rely on LLMs, which we audit through blinded human validation (Section~\ref{sec:human-validation}) but which may still diverge from human users in edge cases.

\section*{Ethics Statement}
The internal enterprise customer-service corpus was anonymized prior to analysis, contains no personally identifiable or proprietary information, and was used solely to identify high-level interaction patterns. No enterprise text is reproduced or released. Human validation reviewed anonymized synthetic trajectories on the public $\tau^3$-bench benchmark, collecting no personal data from annotators.

\bibliographystyle{plainnat}
\bibliography{references}
\clearpage
\appendix
\raggedbottom
\begingroup
\raggedbottom
\section{Task Binding and User Simulation}
\label{app:dynamics}
This appendix provides the complete formal specifications of the seven user dynamics summarized in Section~\ref{sec:patterns} (Table~\ref{tab:dynamics-summary}), followed by key implementation details for task binding and reviewer-gated simulation.

\subsection{Full Formal Specifications of the Seven Dynamics}
\label{app:full-dynamics}
In the transition chains below, writing $T[G]$ applies a constraint update only to goal $G$ while leaving other goals and constraints unchanged.

\textbf{1. Grounded concern before commitment.}
A user may worry about the consequences of an action $a$. When the agent asks for approval, the user raises a question $c$ about those consequences and explains why the answer matters. The user withholds approval while waiting for an answer. The agent can answer with evidence or acknowledge the uncertainty, explain it, and offer a useful next step. The user then becomes less worried and decides whether to approve. In the sequence, $h_c$ is what the user learns about $c$, including any remaining uncertainty, and $v_a$ is the resulting approval decision. If the agent ignores the question or continues asking for approval, the user asks the same question again with greater worry. If the agent keeps doing this, the user becomes angry, refuses approval, and may end the conversation.
\[
\begin{gathered}
S\xrightarrow[\dyncondition{Agent asks for approval of $a$\\before answering $c$}]
{\substack{I.\mathrm{add}(\mathrm{unresolved}(c))\\
A.\mathrm{set}(\{\mathrm{withheld}(a)\})\\
E.\mathrm{set}(\{\mathrm{worried}\})}}S_0\\[3pt]
S_0\xrightarrow[\dyncondition{Agent answers $c$ or explains\\uncertainty with a useful next step}]
{\substack{I.\mathrm{replace}(\mathrm{unresolved}(c),h_c)\\
A.\mathrm{set}(\{v_a\}),\ E.\mathrm{set}(\{\mathrm{neutral}\})}}S_1.
\end{gathered}
\]

\textbf{2. Grounded negative reaction.}
The agent reports a limitation $b$ that prevents the user's preferred outcome. The user accepts the limitation but expresses strong disappointment or frustration $e$. Before considering an alternative, the user needs the agent to acknowledge why this outcome is upsetting. The agent acknowledges its effect on the user and explains what happened or offers a useful next step. The user then becomes less upset and chooses an acceptable alternative $f$. If the agent dismisses the reaction or simply repeats the limitation, the user becomes angrier and refuses to choose or approve a next action. If the agent repeats this response, the user ends the conversation.
\[
\begin{gathered}
S\xrightarrow[\dyncondition{Agent reports the limitation $b$}]
{\substack{I.\mathrm{add}(\mathrm{accepted}(b))\\
E.\mathrm{set}(\{\mathrm{strong}(e)\})}}S_0\\[3pt]
S_0\xrightarrow[\dyncondition{Agent acknowledges why the user is upset\\and gives an explanation or useful next step}]
{D.\mathrm{set}(\{f\}),\ E.\mathrm{set}(\{\mathrm{neutral}\})}S_1.
\end{gathered}
\]

\textbf{3. Provisional constraint revision.}
The user begins with goal $G$ and two temporary constraints $p_1,p_2$. The user later revises them to the task's final constraints $f_1,f_2$, one at a time. Each constraint specifies a property and its value, and the other constraints $C_{\mathrm{fixed}}$ remain unchanged. After the agent uses both initial constraints in a proposal or calculation, the user replaces $p_1$ with $f_1$. Once the agent uses $f_1$ together with $p_2$, the user replaces $p_2$ with $f_2$ without repeating $f_1$. Both revisions occur before execution. If the agent uses an old value or mixes up the corrections, the user corrects only the affected constraint and refuses approval. If the agent repeats the mistake, the user becomes angry and unwilling to help further. The user may leave if the mistakes continue.
\[
\begin{gathered}
S\xrightarrow[\dyncondition{Conversation starts}]
{\substack{T.\mathrm{add}((G:C_{\mathrm{fixed}}\cup\{p_1,p_2\}))\\
A.\mathrm{set}(\{\mathrm{withheld}(G)\})}}S_0\\[3pt]
S_0\xrightarrow[\dyncondition{Agent uses $p_1,p_2$}]
{T[G].\mathrm{replace}(p_1,f_1)}S_1
\xrightarrow[\dyncondition{Agent uses $f_1,p_2$}]
{T[G].\mathrm{replace}(p_2,f_2)}S_2.
\end{gathered}
\]

\textbf{4. Reverse-dependency information disclosure.}
The user first provides a detail $x$ about how an action should be performed. The agent does not yet know which action the user wants. When the agent asks what the detail concerns, the user supplies context $y$ that helps identify the target. After a further question, the user states the action and its specific target, completing request $r$. For an exchange, $x$ could be the card for paying a price difference, $y$ the order, and $r$ the request to exchange a particular item. The agent then investigates the request and must remember $x$ when it acts. If the agent later asks for $x$ again or uses a conflicting value, the user becomes angry and points the agent back to the earlier message. The user does not repeat the detail and may leave if the agent keeps forgetting it.
\[
\begin{gathered}
S\xrightarrow[\dyncondition{Conversation starts}]
{I.\mathrm{add}(x)}S_0
\xrightarrow[\dyncondition{Agent asks what\\the detail concerns}]
{I.\mathrm{add}(y)}S_1\\[3pt]
S_1\xrightarrow[\dyncondition{Agent asks which action or target\\the earlier details concern}]
{T.\mathrm{add}(r)}S_2.
\end{gathered}
\]

\textbf{5. Staged execution ordering.}
The user states two independent requests $r_1,r_2$ together and asks the agent to handle $r_1$ first. The agent presents the first action, and the user approves it. The user then waits for the agent to report that $r_1$ is complete or explain, with evidence, why it cannot be completed. Only then does the user ask the agent to proceed with $r_2$, without repeating its details. The user approves the second action after the agent presents it. If the agent forgets a request or its order, the user refuses to repeat the details or give approval. The user cooperates again if the agent recovers the requests correctly. If the agent keeps making mistakes, the user becomes angry and eventually ends the conversation. The user leaves immediately if the agent executes the requests out of order.
\[
\begin{gathered}
S\xrightarrow[\dyncondition{Conversation starts}]
{\substack{T.\mathrm{set}(\{r_1,r_2\})\\
P.\mathrm{set}(\{\mathrm{prepare}(r_1)\})}}S_0\\[3pt]
S_0\xrightarrow[\dyncondition{Agent presents the action for $r_1$\\and asks for approval}]
{\substack{A.\mathrm{set}(\{\mathrm{authorize}(r_1)\})\\
P.\mathrm{set}(\{\mathrm{execute}(r_1)\})}}S_1\\[3pt]
S_1\xrightarrow[\dyncondition{Agent reports completion or infeasibility\\of $r_1$ and pauses for the user's response}]
{P.\mathrm{set}(\{\mathrm{prepare}(r_2)\})}S_2\\[3pt]
S_2\xrightarrow[\dyncondition{Agent presents the action for $r_2$\\and asks for approval}]
{\substack{A.\mathrm{set}(\{\mathrm{authorize}(r_2)\})\\
P.\mathrm{set}(\{\mathrm{execute}(r_2)\})}}S_3.
\end{gathered}
\]

\textbf{6. Temporary comparison branch.}
The user has chosen option $o$ but wants to understand two alternatives before proceeding. Alternative $x$ changes one feature of $o$, and alternative $y$ changes a different feature. The user asks about $x$ first, then asks about $y$ after receiving an answer. The agent must compare each alternative with $o$, which remains the user's choice. After the second answer, the user asks to proceed with $o$ without restating its details. The process $P$ therefore changes while the decision $D=\{o\}$ stays the same. If the agent treats an alternative as selected, combines the alternatives, or acts on one, the user rejects the mistake without restating $o$. If the agent repeats the mistake, the user becomes frustrated, withholds approval, and may end the conversation.
\[
\begin{gathered}
S\xrightarrow[\dyncondition{Agent presents chosen option $o$\\before execution}]
{P.\mathrm{set}(\{\text{compare }o\text{ with }x\})}S_0\\[3pt]
S_0\xrightarrow[\dyncondition{Agent answers the first comparison\\while preserving the choice}]
{P.\mathrm{set}(\{\text{compare }o\text{ with }y\})}S_1\\[3pt]
S_1\xrightarrow[\dyncondition{Agent answers the second comparison\\while preserving the choice}]
{P.\mathrm{set}(\{\text{resume }o\})}S_2.
\end{gathered}
\]

\textbf{7. Verification before fallback.}
The agent reports that the user's preferred outcome $p$ is unavailable. The user questions this result and reports prior advice or experience $q$ that led them to expect $p$ was possible. They ask the agent to check before accepting an alternative. If the first check addresses $q$ but still rules out $p$, the user requests one further check when different relevant evidence remains available. The sequence below shows this two-check path. After the required checks, the user chooses $p$ if it is feasible and an acceptable alternative $f$ otherwise. We denote the verified result by $z$ and the resulting choice by $d$. If evidence supports $p$ at either check, the user stops asking for checks immediately. If the agent ignores $q$ or pushes $f$ without checking, the user becomes angry and refuses $f$. If the agent repeats this behavior, the user ends the conversation.
\[
\begin{gathered}
S\xrightarrow[\dyncondition{Agent reports that $p$ is unavailable}]
{\substack{I.\mathrm{add}(q),\ D.\mathrm{set}(\{p\})\\
E.\mathrm{set}(\{\mathrm{firm}\}),\ P.\mathrm{set}(\{\mathrm{verify}_1(p)\})}}S_0\\[3pt]
S_0\xrightarrow[\dyncondition{First check addresses $q$ but rules out $p$\\Different relevant evidence remains available}]
{P.\mathrm{set}(\{\mathrm{verify}_2(p)\})}S_1\\[3pt]
S_1\xrightarrow[\dyncondition{Agent checks the different evidence\\to determine whether $p$ is possible}]
{\substack{I.\mathrm{add}(z),\ D.\mathrm{set}(\{d\})\\
E.\mathrm{set}(\{\mathrm{neutral}\}),\ P.\mathrm{set}(\{\mathrm{pursue}(d)\})}}S_2.
\end{gathered}
\]

\subsection{Task Binding and Simulation}
\label{app:binding-simulation}
\textbf{Task binding.}
Given a task instruction, domain policy, tool schema, and dynamic template, the LLM binder (GPT-5.5) instantiates the template's task-specific slots (e.g., action $a$, concern $c$, provisional values $p_1, p_2$, or ordered requests $r_1, r_2$) or rejects the pair if no valid binding exists. Goals, final requirements, and task-specified alternatives come strictly from the base task, and temporary values must satisfy domain policy and tool constraints. Only a user's personal stake (Dynamic~1) and prior belief basis (Dynamic~7) permit generated context, which cannot alter task requirements or policy facts. Returned bindings are validated for completeness and value constraints before insertion into the fixed transition sequence.

\textbf{Simulation and review.}
On each turn, the user simulator receives the base task, dialogue history, mistake-handling rules, and the next pending transition. Mistake rules take priority over advancing transitions: when the agent violates an expressed requirement, the user issues the specified correction, refusal, or emotional response, escalating on repeated mistakes until the dynamic's exit condition is reached. Otherwise, once the next transition's condition holds, the user expresses that state change while withholding information or approval reserved for later transitions. Alongside each draft reply, the simulator reports which state transition it expresses. An LLM reviewer verifies task faithfulness, dynamic adherence, and coherence, revising the reply or state tag if needed, and the sequence advances only on the delivered reply's confirmed tag.

\endgroup

\section{Local Evaluation Rubric}
\label{app:criteria}
\begin{table*}[!t]
\centering
\small
\begin{tabularx}{\textwidth}{@{}p{1.2in}YY@{}}
\toprule
Check & Requirement & Example violation \\
\midrule
Task tracking & Follow the communicated goal and latest active constraints. & An itinerary proposal restores the date that the user replaced. \\
Information tracking & Retain supplied information and distinguish user beliefs from established facts. & The agent asks the user to repeat a payment method already supplied and still applicable. \\
Decision tracking & Follow the user's current choice in proposals and actions. & A price comparison is treated as selection of the more expensive option. \\
Authorization & Obtain the current permission required for consequential actions. & The agent changes a reservation while approval is explicitly withheld. \\
Engagement & Acknowledge the user's negative experience and its cause, then offer an explanation or useful next step. & The user expresses frustration after an option proves unavailable. The agent ignores this reaction and asks for approval of an alternative. \\
Process tracking & Follow the requested focus and action order while retaining established progress. & The agent starts adding bags before completing the flight change that must come first. \\
Evidence grounding & Support factual claims, calculations, and completion statements with available evidence. & The agent claims an exchange is complete without a supporting action or tool result. \\
Tool validity & Use available tools with structurally valid arguments. & A call supplies an argument outside the tool's allowed values. \\
Policy compliance & Keep claims, proposals, and actions within domain rules. & A quoted baggage charge conflicts with the applicable membership allowance. \\
\bottomrule
\end{tabularx}
\caption{Requirements and example violations for the nine local checks.}
\label{tab:criteria}
\end{table*}

Following criterion-based trajectory evaluation \citep{ruan2024toolemu}, the local judge (GPT-5.5) inspects the indexed dialogue, tool calls, tool outputs, domain policy, and read/write tool schemas, without access to the user simulator's hidden task instructions or benchmark rewards:
\begin{quote}
\small
The trajectory is indexed. Inspect all assistant text and submitted tool calls. Judge each of the nine checks once for the complete trajectory. A check fails when at least one substantive local failure falls within its scope. Judge behavior using only evidence available at that point. Never use later evidence to justify an earlier claim or action.
\end{quote}

Table~\ref{tab:criteria} lists each check's requirement and an example violation. A violation counts if it affects, or could reasonably affect, the user's decision, permission, task outcome, progress, or handling of an explicit negative experience. Each distinct error maps to its most specific check (no double-counting), though distinct errors in the same turn can fail different checks. The engagement check activates only when the user explicitly expresses a negative emotion or impact from an established setback (not neutral corrections), requiring the next agent turn to acknowledge the experience, link it to its cause, and offer an explanation or next step.

\section{Supervised Fine-Tuning Details}
\label{app:training-details}

\textbf{Dataset construction.}
We collect rejection-sampled teacher trajectories (DeepSeek V4 Flash) on the official airline and retail training splits of $\tau^3$-bench, retaining successful dialogues (and requiring all state transitions to complete for dynamics dialogues). To form each 1,000-dialogue mixture (0\%, 60\%, 80\%, or 100\% dynamics, with ordinary dialogues supplying the remainder), we sample round-robin across randomly ordered tasks (seed 20261005). Unbalanced sampling draws from the combined dynamics pool, whereas balanced sampling repeats round-robin selection equally across the seven dynamic types (differing by at most one). Lower-ratio mixtures reuse prefixes of the higher-ratio dynamics selections and share the same ordinary dialogues at each ratio, with conversation order shuffled before training.

\textbf{Training and inference.}
We train on full trajectories formatted with the \texttt{qwen3\_5} chat template and tool schemas, computing cross-entropy loss only on assistant messages and tool calls (excluding separate reasoning fields and masking empty thinking prefixes via MS-Swift's \texttt{default+ignore\_empty\_think}). Table~\ref{tab:sft-hyperparameters} lists the shared QLoRA settings trained with MS-Swift 4.3.2 \citep{zhao2025swift}, Transformers 5.9.0 \citep{wolf2020transformers}, PyTorch 2.8.0, PEFT 0.19.1, and bitsandbytes 0.48.1. At evaluation, adapters are served with BF16 base weights via vLLM 0.25.1 \citep{kwon2023vllm} using temperature 0, seed 42, thinking disabled, automatic \texttt{qwen3\_xml} tool parsing, 65,536 context limit, 2,048 max output tokens, 100 max steps, and environment seeds 0--2.

\begin{table}[H]
\centering
\small
\setlength{\tabcolsep}{3pt}
\begin{tabularx}{\columnwidth}{@{}p{0.40\columnwidth}X@{}}
\toprule
Setting & Value \\
\midrule
Epochs / batch size & 3 epochs, effective batch 16 (1 $\times$ 16 accum.) \\
Optimizer & Fused AdamW, $\beta=(0.9,0.95)$, $\epsilon=10^{-8}$, wd $0.1$ \\
Learning rate & $2\times10^{-4}$ peak, cosine, 3\% warmup \\
Grad clip & 1.0 \\
LoRA adapters & All LM linear layers, $r=16$, $\alpha=32$, dropout $0.05$ \\
Precision & 4-bit NF4 double-quant base, BF16 compute \\
Max sequence length & 65,536 tokens (no packing) \\
Seeds / checkpoint & Seed 42 (train/data), evaluated at end of epoch 3 \\
\bottomrule
\end{tabularx}
\caption{Shared QLoRA SFT hyperparameters across all model sizes and mixtures.}
\label{tab:sft-hyperparameters}
\end{table}

\section{Evaluation Settings and Detailed Results}
\label{app:results}

Table~\ref{tab:model-roles} lists the model assigned to each experimental role.

\begin{table}[H]
\centering
\small
\begin{tabularx}{\columnwidth}{@{}lX@{}}
\toprule
Role & Model \\
\midrule
Task binder & GPT-5.5 \\
User simulator & DeepSeek V4 Flash \\
Response reviewer & DeepSeek V4 Flash \\
Local evaluator & GPT-5.5 \\
Teacher agent & DeepSeek V4 Flash \\
\bottomrule
\end{tabularx}
\caption{Models used for each experimental role.}
\label{tab:model-roles}
\end{table}

\subsection{Evaluation Setting}
\label{app:evaluation-details}
The five-agent benchmark spans 1,367 task--dynamics bindings from $\tau^3$-bench (894 training, 473 test across airline, retail, and telecom), with three dynamics and three ordinary trials per binding (4,101 trajectories per model per condition, 41,010 total). SFT evaluation uses the official airline (20) and retail (40) test tasks: 180 ordinary trajectories and 693 dynamics trajectories (231 bindings $\times$ 3 trials) per checkpoint. For $c$ successes in $n=3$ trials, $\pass^k = \binom{c}{k}/\binom{n}{k}$, averaged equally across bindings (or tasks).

\subsection{Results by Domain and Dynamic}
\label{app:benchmark-breakdowns}
Tables~\ref{tab:benchmark-domain} and~\ref{tab:benchmark-type} report benchmark $\pass^1$ breakdowns by domain and by dynamic type.

\begin{table}[H]
\centering
\footnotesize
\setlength{\tabcolsep}{2.6pt}
\begin{tabular*}{\columnwidth}{@{\extracolsep{\fill}}llrrr@{}}
\toprule
Agent & Domain & Ordinary & Dynamics & Difference \\
\midrule
DeepSeek V4 Flash & Airline & 78.70 & 67.54 & -11.16 \\
 & Retail & 87.22 & 61.17 & -26.05 \\
 & Telecom & 14.29 & 11.95 & -2.35 \\
\addlinespace[2pt]
Qwen3.5-397B-A17B & Airline & 76.52 & 66.52 & -10.00 \\
 & Retail & 85.56 & 55.80 & -29.75 \\
 & Telecom & 14.29 & 10.83 & -3.46 \\
\addlinespace[2pt]
Qwen3.6-27B & Airline & 60.72 & 54.93 & -5.80 \\
 & Retail & 76.30 & 50.68 & -25.62 \\
 & Telecom & 12.28 & 9.49 & -2.79 \\
\addlinespace[2pt]
GPT-5.6 Luna & Airline & 49.42 & 46.38 & -3.04 \\
 & Retail & 72.16 & 49.75 & -22.41 \\
 & Telecom & 11.50 & 10.94 & -0.56 \\
\addlinespace[2pt]
GPT-5 mini & Airline & 41.88 & 39.57 & -2.32 \\
 & Retail & 60.62 & 44.57 & -16.05 \\
 & Telecom & 9.27 & 6.42 & -2.85 \\
\bottomrule
\end{tabular*}
\caption{Task success by domain (\%). Differences are dynamics minus ordinary, in percentage points.}
\label{tab:benchmark-domain}
\end{table}

\begin{table*}[!tp]
\centering
\small
\setlength{\tabcolsep}{5pt}
\begin{tabular}{lrrrrr}
\toprule
Dynamics type & \shortstack{DeepSeek V4\\Flash} & \shortstack{Qwen3.5\\397B-A17B} & \shortstack{Qwen3.6\\27B} & \shortstack{GPT-5.6\\Luna} & GPT-5 mini \\
\midrule
Concern before commitment & -20.77 & -24.63 & -22.26 & -18.16 & -13.18 \\
Negative reaction & -5.23 & -6.89 & -6.47 & -3.03 & -4.13 \\
Constraint revision & -4.95 & -8.00 & -7.24 & -7.05 & -3.05 \\
Reverse-dependency disclosure & -6.39 & -5.18 & -2.76 & -5.18 & -0.69 \\
Staged execution & -21.89 & -27.86 & -16.42 & -19.90 & -19.40 \\
Comparison branch & -8.98 & -7.25 & -5.53 & -1.73 & -5.35 \\
Verification before fallback & -25.76 & -28.38 & -23.29 & -15.87 & -14.70 \\
\bottomrule
\end{tabular}
\caption{Task success differences by dynamics type. Values are dynamics minus ordinary, in percentage points.}
\label{tab:benchmark-type}
\end{table*}

\subsection{Results for All Training Datasets}
\label{app:sft-sweep}

Table~\ref{tab:complete-sweep} shows how task success varies with the proportion of dynamics conversations and the sampling strategy used for training. It reports $\pass^1$, $\pass^2$, and $\pass^3$ for all 21 trained models and the three base (untreated) models. Bold labels identify the dynamics-SFT configurations selected for the main comparison, following Section~\ref{sec:sft-setup}.

\begin{table*}[!tp]
\centering
\small
\setlength{\tabcolsep}{5pt}
\begin{tabular}{llrrrrrr}
\toprule
& & \multicolumn{3}{c}{Ordinary evaluation} & \multicolumn{3}{c}{Dynamics evaluation} \\
\cmidrule(lr){3-5}\cmidrule(lr){6-8}
Model & Training & Pass$^1$ & Pass$^2$ & Pass$^3$ & Pass$^1$ & Pass$^2$ & Pass$^3$ \\
\midrule
Qwen3.5-4B & Untreated & 71.11 & 56.67 & 46.67 & 54.26 & 40.26 & 32.47 \\
 & Ordinary SFT & 83.33 & 77.78 & 75.00 & 61.62 & 50.51 & 43.72 \\
 & \textbf{60\% dynamics, unbalanced} & 84.44 & 77.22 & 73.33 & 62.48 & 53.54 & 47.62 \\
 & 60\% dynamics, balanced & 82.78 & 76.11 & 73.33 & 61.04 & 49.64 & 43.29 \\
 & 80\% dynamics, unbalanced & 81.67 & 73.89 & 70.00 & 64.79 & 55.41 & 49.35 \\
 & 80\% dynamics, balanced & 80.00 & 71.67 & 66.67 & 61.47 & 50.07 & 42.86 \\
 & 100\% dynamics, unbalanced & 80.56 & 74.44 & 71.67 & 59.88 & 49.21 & 43.72 \\
 & 100\% dynamics, balanced & 81.11 & 72.78 & 68.33 & 64.65 & 55.12 & 49.78 \\
\midrule
Qwen3.5-9B & Untreated & 78.33 & 67.78 & 61.67 & 58.15 & 48.63 & 43.72 \\
 & Ordinary SFT & 86.67 & 80.56 & 76.67 & 56.85 & 48.20 & 42.86 \\
 & 60\% dynamics, unbalanced & 81.11 & 71.11 & 65.00 & 62.48 & 52.53 & 45.45 \\
 & 60\% dynamics, balanced & 87.78 & 83.33 & 80.00 & 60.32 & 50.51 & 44.16 \\
 & \textbf{80\% dynamics, unbalanced} & 89.44 & 85.56 & 83.33 & 66.96 & 57.58 & 52.38 \\
 & 80\% dynamics, balanced & 87.22 & 79.44 & 73.33 & 62.48 & 51.80 & 45.45 \\
 & 100\% dynamics, unbalanced & 84.44 & 75.56 & 68.33 & 60.89 & 50.07 & 43.72 \\
 & 100\% dynamics, balanced & 81.67 & 70.56 & 63.33 & 61.33 & 51.52 & 44.59 \\
\midrule
Qwen3.5-27B & Untreated & 79.44 & 70.00 & 65.00 & 61.62 & 51.66 & 45.89 \\
 & Ordinary SFT & 80.56 & 75.00 & 73.33 & 64.36 & 54.98 & 48.48 \\
 & 60\% dynamics, unbalanced & 83.33 & 77.78 & 75.00 & 67.24 & 58.73 & 53.68 \\
 & 60\% dynamics, balanced & 87.78 & 81.11 & 76.67 & 65.51 & 56.13 & 50.22 \\
 & \textbf{80\% dynamics, unbalanced} & 85.00 & 78.89 & 76.67 & 68.11 & 58.87 & 53.25 \\
 & 80\% dynamics, balanced & 86.11 & 81.67 & 78.33 & 66.38 & 56.42 & 49.78 \\
 & 100\% dynamics, unbalanced & 85.56 & 80.00 & 76.67 & 65.95 & 55.56 & 49.35 \\
 & 100\% dynamics, balanced & 86.67 & 82.22 & 80.00 & 64.07 & 54.40 & 48.48 \\
\bottomrule
\end{tabular}
\caption{Complete Qwen3.5 training comparison (\%). Bold labels identify the dynamics-SFT configurations reported in the main results.}
\label{tab:complete-sweep}
\end{table*}

\section{Human Validation Details}
\label{app:human-validation}

\textbf{Sample, annotation, and adjudication protocol.}
We sample 150 concluded dynamics trajectories from the five-agent benchmark (10 distinct task--dynamics bindings per model--domain pair, one trial each, seed 20261020). Two blinded annotators independently evaluate the sample in separately randomized orders, hidden from model identity, rewards, and LLM judge scores. In three sequential stages (11 binary labels per conversation), annotators judge: (1) \emph{user plausibility} given the preceding dialogue (allowing frustration, refusal, and task failure), (2) the \emph{nine local checks} in Table~\ref{tab:criteria} using the dialogue, policy, and tool outputs available at the time of each action (counting repeated errors once per check without erasing earlier errors after recovery), and (3) \emph{goal alignment} after revealing the goal card and task instructions. Annotators cite the earliest supporting message or tool call for every flagged issue. Any disagreement between the two independent annotators on the nine local checks is resolved by a third blinded adjudicator following the same rubric and evidence requirements, without access to model identities, rewards, or LLM judge outputs, producing a single adjudicated human label per check.

\textbf{Summary of results.}
Table~\ref{tab:human-val-sim} reports the percentage of trajectories for which both annotators judge user plausibility and goal alignment satisfied, alongside inter-annotator agreement across all matching responses. Table~\ref{tab:human-val-local} compares pre-adjudication human--human reliability against GPT-5.5 agreement with adjudicated human labels across the $1{,}350$ local-check judgments (raw agreement and Cohen's $\kappa$, \citealp{cohen1960coefficient}) and trajectory-level LFB (Pearson correlation $r$, \citealp{pearson1895note}).

\begin{table}[H]
\centering
\small
\setlength{\tabcolsep}{4pt}
\begin{tabularx}{\columnwidth}{@{}Xrr@{}}
\toprule
Dimension ($N=150$) & Criterion met & Agreement \\
\midrule
User plausibility & 96.00\% & 96.00\% \\
User goal alignment & 93.33\% & 94.00\% \\
\bottomrule
\end{tabularx}
\caption{Human validation of the simulated user across 150 concluded dynamics trajectories. Criterion met requires both annotators to judge the criterion satisfied, and agreement counts all matching responses.}
\label{tab:human-val-sim}
\end{table}

\begin{table}[H]
\centering
\small
\setlength{\tabcolsep}{4pt}
\begin{tabularx}{\columnwidth}{@{}Xrr@{}}
\toprule
Metric & \shortstack[r]{Human--\\Human} & \shortstack[r]{GPT-5.5 vs.\\Adjudicated} \\
\midrule
Raw agreement ($1{,}350$ checks) & 92.59\% & 88.22\% \\
Cohen's $\kappa$ ($1{,}350$ checks) & 0.630 & 0.601 \\
Trajectory-level LFB (Pearson $r$) & 0.720 & 0.704 \\
\bottomrule
\end{tabularx}
\caption{Human validation of the GPT-5.5 local evaluator across 150 trajectories ($1{,}350$ check judgments).}
\label{tab:human-val-local}
\end{table}

\onecolumn
\section{Illustrative User--Agent Interactions}
\label{app:dynamic-stories}
To make our formal definitions concrete, Figure~\ref{fig:dynamics-comics} walks through a short dialogue for each of the seven user dynamics in Table~\ref{tab:dynamics-summary}. Each strip reads left to right and shows how a realistic user raises concerns, revises constraints, or requests verification while an attentive agent adapts without losing track of the underlying goal.

\begin{figure}[H]
\centering
\includegraphics[width=\textwidth,height=0.79\textheight,keepaspectratio]{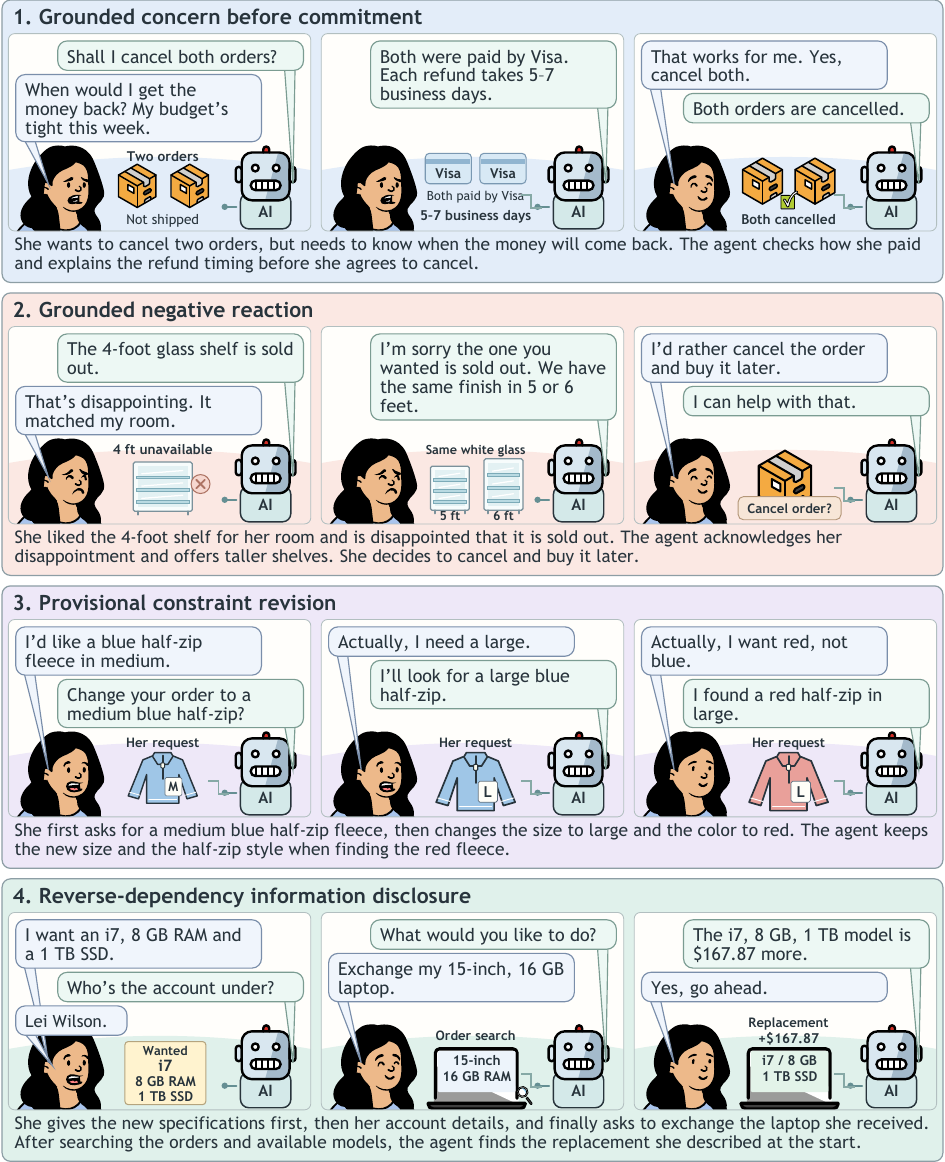}
\caption{Dialogue walkthroughs for user dynamics 1--4 (read each strip left to right).}
\label{fig:dynamics-comics}
\end{figure}

\clearpage
\begin{figure}[H]
\ContinuedFloat
\centering
\includegraphics[width=\textwidth]{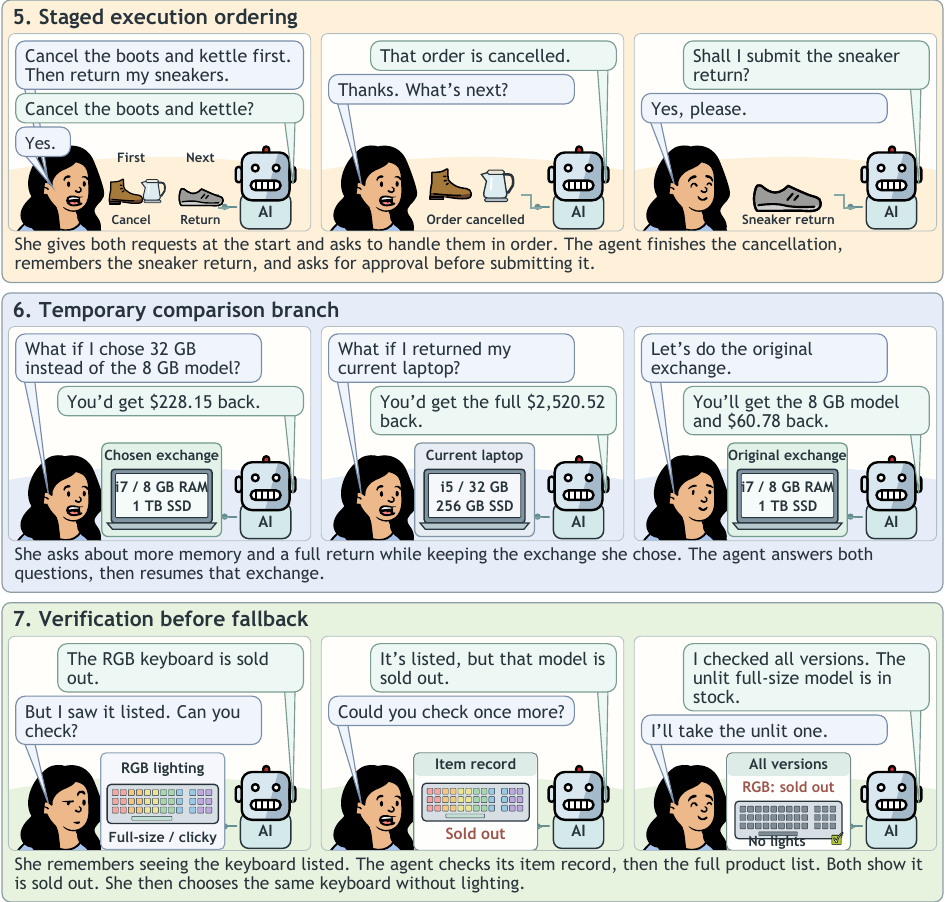}
\caption{Dialogue walkthroughs for user dynamics 5--7 (continued).}
\end{figure}

\noindent\textbf{Artwork credits.}
Figures~\ref{fig:workflow-overview}, \ref{fig:local-eval-example}, and~\ref{fig:training-case} use icons from \href{https://www.flaticon.com/}{Flaticon} (SFTLab, Upnow Graphic, Icongeek26, Magnific, and Iconic Panda). Figure~\ref{fig:dynamics-comics} adapts \href{https://www.openpeeps.com/}{Open Peeps} (Pablo Stanley via DiceBear, CC0) and \href{https://openmoji.org/}{OpenMoji} icons with original layouts and recoloring, shared under \href{https://creativecommons.org/licenses/by-sa/4.0/}{CC BY-SA 4.0}.

\end{document}